\PassOptionsToPackage{table,svgnames}{xcolor}
\documentclass[11pt,letterpaper]{mystyle}
\usepackage{adjustbox,multirow,makecell,wrapfig}
\usepackage{algorithm,algorithmic}
\usepackage{listings,fontawesome5}
\usepackage[comma,authoryear,compress]{natbib}
\tcbuselibrary{listings,breakable,skins}
\usepackage{xurl}
\ifdefined\XeTeXversion
\fi

\newcommand{\SystemName}{\textit{\textcolor{darkgray}{\textbf{RoboLive}}}}
\newcommand{\ParadigmName}{\textit{\textcolor{darkgray}{\textbf{Latent2Target}}}}
\newcommand{\MethodName}{\SystemName}

\newcommand{\bx}[1]{}
\newcommand{\huan}[1]{}
\newcommand{\realhuan}[1]{}

\title{RoboLive: Real-Time Robot Manipulation with\\Vision Language Models through Latent Grounding}
\runningtitle{RoboLive: Real-Time Robot Manipulation with Vision Language Models through Latent Grounding}

\author{Bingxuan Li}
\author{Yizhuo Wu}
\author{Siqi Song}
\author{Rui Yang}
\author{Tong Zhang}
\author{Huan Zhang}
\affil{\raisebox{-0.4em}{\includegraphics[height=1.3em]{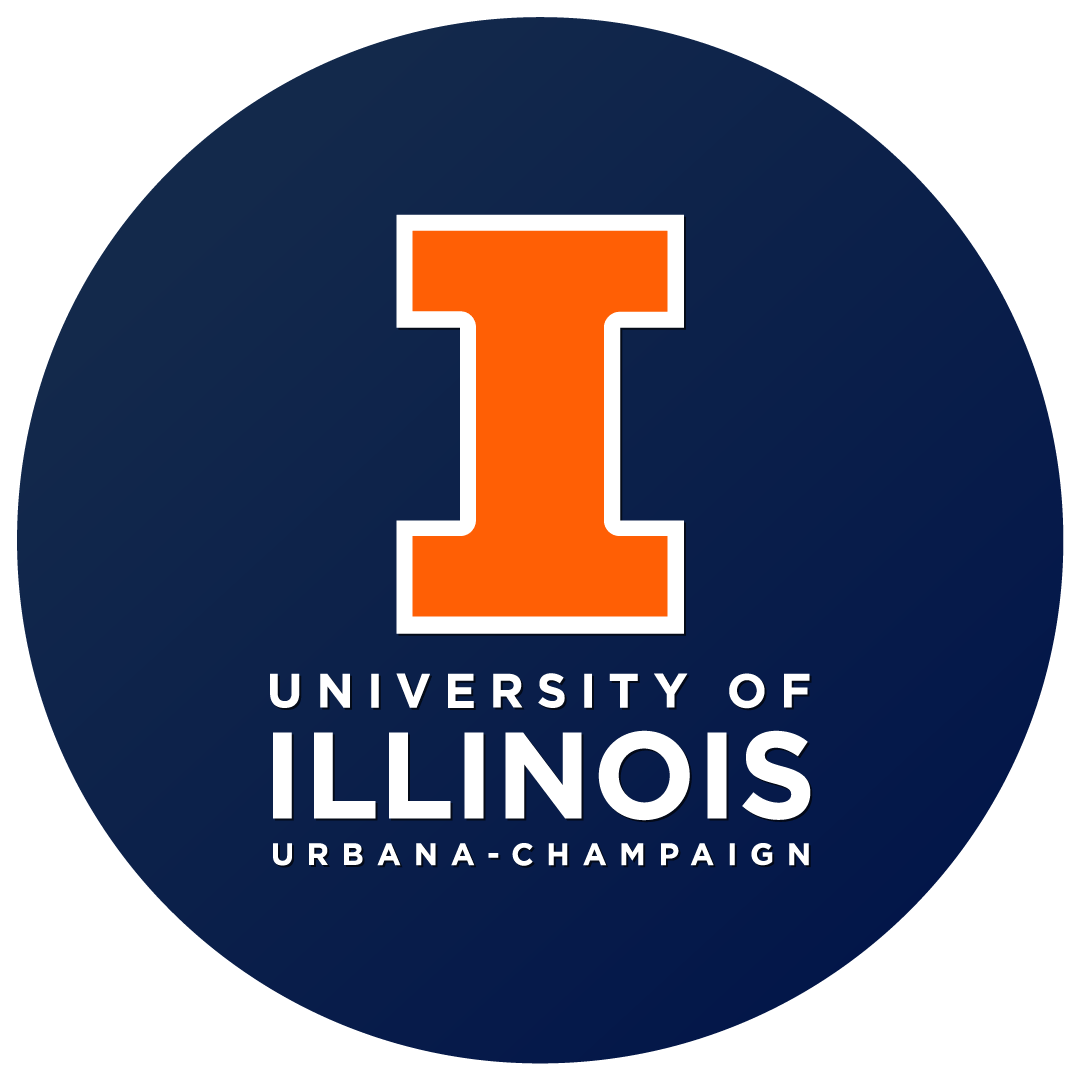}}\hspace{0.3em}University of Illinois Urbana-Champaign\\\rule{0pt}{1.9em}\normalsize\href{https://robolive-latent2target.github.io/}{\textcolor[HTML]{2F5D8F}{\faGlobe\hspace{0.4em}\texttt{https://robolive-latent2target.github.io}}}}

\hypersetup{
  pdftitle={RoboLive: Real-Time Robot Manipulation with Vision Language Models through Latent Grounding},
  pdfauthor={Bingxuan Li, Yizhuo Wu, Siqi Song, Rui Yang, Tong Zhang, Huan Zhang}
}
\addtocontents{toc}{\protect\setcounter{tocdepth}{-1}}
\begin{document}
\maketitle
\begingroup
\setlength{\intextsep}{6pt}
\begin{figure}[H]
    \captionsetup{font=footnotesize,skip=4pt}
    \centering
    \includegraphics[width=\linewidth]{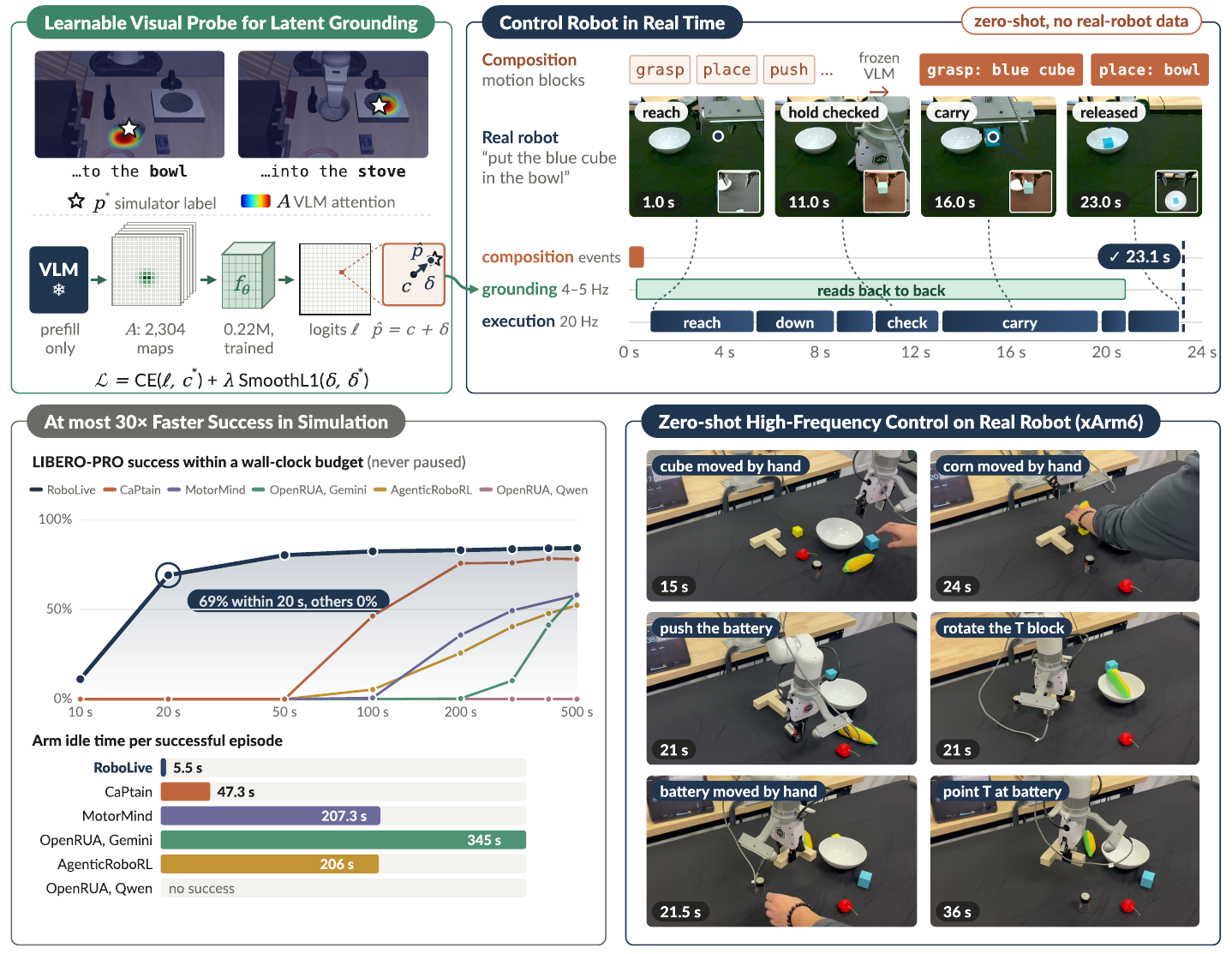}
    \caption{\textbf{\SystemName{} lets the frozen VLM control the real robot in real time:} We present \ParadigmName{}, where we train a learnable visual probe with relative small dataset in simulation to read action targets from the VLM's attention after prefill without decoding. We develop \SystemName{} around  \ParadigmName{} for real-time robot manipulation, which can zero shortly transfer to the real robot without retraining on any real robot data.}
    \label{fig:teaser}
\end{figure}
\endgroup
\begingroup
\fontsize{10}{11.5}\selectfont
\setlength{\parskip}{3pt}
\titlespacing*{\section}{3pt}{7pt}{8pt}
\hypertarget{abstract}{}
\section*{Abstract}
General-purpose vision-language models (VLMs) enable robots to follow novel instructions without task-specific policy training, yet existing VLM-based agentic robots frameworks or robot use agents are too slow for dynamic environments, because they pause to generate code or invoke tools. Motivated by the hypothesis that the frozen VLM's internal attention already encodes rich spatial and action information, we present \ParadigmName{}, a control interface that reads continuous action targets directly from VLM latents. The lightweight probe extracts these targets from attention maps after the prefill, requiring neither token decoding nor external perception models. The trained probe with \ParadigmName{} localizes targets more accurately than decoded bounding boxes, decoded points, and VLM-assisted SAM~3, while running 17$\times$ faster than decoded boxes. Built around \ParadigmName{}, we develop \SystemName{} to leverage the VLM to compose compact motion blocks into task-specific plans, executed by a multi-rate harness that decouples event-driven composition, continuous latent grounding, and 20\,Hz control. On LIBERO-PRO evaluated without pausing the simulator, \SystemName{} succeeds 6 times faster than the strongest robot use agent baseline, and achieves the highest success rate at every time budget. On a real-time benchmark for grasping moving objects, \SystemName{} succeeds where all baselines fail, and it transfers zero-shot to a real robot without retraining.

\par\endgroup

\section{Introduction}
\label{sec:intro}

General-purpose vision-language models (VLMs) enable robots to follow new instructions without task-specific policy training~\citep{liang2023code,fu2026capx,li2026motormind}. Translating this flexibility into real-time manipulation, however, remains challenging. Agentic systems typically ask the VLM to generate a program or invoke tools, leaving the robot waiting for an answer while its environment continues to evolve. With the simulator paced to wall-clock time, recent systems~\citep{fan2026captain,liu2026agenticroborl,chu2026openrua} leave the arm idle for 47 to 345\,s per success, and none solves a LIBERO-PRO task within 50\,s. Vision-language-action (VLA) models provide responsive control at tens of hertz~\citep{black2025pi05}, but learn their actions from large robot datasets and often require fine-tuning when objects, layouts, or instructions change~\citep{kim2025openvla,zhou2026liberoprorobustfairevaluation}. Our goal is to preserve the generality of a frozen VLM while enabling the robot to respond continuously during physical interaction.

One of the central bottleneck is the coupling between discrete task reasoning and continuous target updates. Selecting the next action requires reasoning about the task; executing that action requires keeping its spatial target current as the scene changes. Existing agentic interfaces commonly obtain targets by decoding coordinates as text or invoking external perception tools, tying these updates to a costly model-and-tool cycle. A target can therefore become stale before the robot acts on it. We hypothesize that VLM's attention already contains spatial information about queried objects after a single prefill~\citep{zhang2025mllmsknow,kang2025fewheads}. We propose to separate the two computations: let the VLM decode discrete decisions when needed, while reading continuous action targets directly from its latent representations as the robot moves. For this separation to support manipulation, the latent readout must be precise enough to guide a grasp, conditioned on the action being executed, and inexpensive enough to refresh repeatedly. Action conditioning is essential because the relevant target changes over the course of a task: grasping requires locating the object, whereas placing requires locating the receptacle. The action representation must make this distinction explicit, and the execution system must incorporate updated targets without waiting for another decision.

We present \SystemName{}, a real-time manipulation system built around \ParadigmName{}, a control interface that reads continuous action targets from a frozen VLM. The system connects discrete reasoning to responsive execution through three contributions:
\begin{itemize}
    \item \textbf{\ParadigmName{}: action-conditioned latent grounding.}
    We train a lightweight probe that maps the attention of a single prefill to the target of the current action, without decoding or an external perception model. The probe updates targets at 4 to 5\,Hz.

    \item \textbf{Compositional action representation.}
    The VLM composes a compact set of motion blocks, including grasp, place, and push, into task-specific plans. These blocks let the VLM specify which action to execute and which object it concerns, while \ParadigmName{} continuously supplies the spatial target needed to carry out that action.

    \item \textbf{Multi-rate execution harness.}
    \SystemName{} combines event-driven action composition, continuous latent grounding at 4 to 5\,Hz, and a 20\,Hz controller that drives the robot toward the latest available target. The three loops run asynchronously, allowing motion and target updates to continue during high-level reasoning.
\end{itemize}

On LIBERO-PRO with the simulator never paused, \SystemName{} succeeds 6 to 30 times faster than four agentic baselines and achieves the highest success rate at every evaluated time budget. On held-out frames, the \ParadigmName{} probe is the most accurate grounding method we evaluate and runs 17 times faster than decoded bounding-box prediction. On a real-time benchmark for grasping moving objects, \SystemName{} succeeds where all baselines fail. The probe, trained only in simulation, also transfers zero-shot to the real robot.
\section{Related Work}
\label{sec:related_work}

Table~\ref{tab:related_work_comparison} places \MethodName{} among the closest systems. Vision-language-action policies act quickly but learn their actions from robot data, and agentic systems use general models without policy training but stop the robot for every model call and add external perception. \MethodName{} is the only system in the table that keeps a general VLM frozen, needs no extra perception model, and still controls the robot in real time, with a 20\,Hz servo loop that keeps the arm moving while the model thinks.

\subsection{Vision-Language-Action Models and Fast Robot Control}
Vision-language-action (VLA) models such as RT-2, Octo, OpenVLA, $\pi_0$, $\pi_{0.5}$ and GR00T map images and instructions directly to robot actions~\citep{brohan2023rt2,octomodelteam2024octoopensourcegeneralistrobot,kim2025openvla,black2025pi0,black2025pi05,nvidia2025gr00tn1,gr00tn15}. Many works make these policies fast enough for closed-loop control. Action chunking predicts several future actions per inference call~\citep{zhao2023act}, FAST compresses action sequences into fewer tokens~\citep{pertsch2025fast}, and OpenVLA-OFT combines parallel decoding with chunking~\citep{kim2025fine}. Real-time chunking, SmolVLA and VLASH run inference asynchronously so that the robot keeps executing the current chunk while the next one is computed~\citep{black2025rtc,shukor2025smolvla,tang2025vlash}. Dual-system designs such as GR00T N1, Hi Robot, RoboDual, HiRT and Fast-in-Slow pair a slow reasoning model with a fast action module~\citep{nvidia2025gr00tn1,shi2025hirobot,bu2024robodual,zhang2024hirt,chen2025fastinslow}. All of these systems obtain their speed from action experts trained on robot demonstrations, and their behavior in new scenes and embodiments usually depends on further robot data and fine-tuning~\citep{kim2025fine,zhou2026liberoprorobustfairevaluation}. 

\begin{table*}[t]
\centering
\footnotesize
\setlength{\tabcolsep}{4pt}
\renewcommand{\arraystretch}{1.22}
\definecolor{rwGroup}{HTML}{EEF1F5}
\definecolor{rwStripe}{HTML}{F8F8F6}
\definecolor{rwOurs}{HTML}{E3EEFB}
\definecolor{rwYes}{HTML}{16996A}
\definecolor{rwNo}{HTML}{C2C1BA}
\newcommand{\yes}{\textcolor{rwYes}{\ding{51}}}
\newcommand{\no}{\textcolor{rwNo}{\ding{55}}}
\newcommand{\na}{\textcolor{rwNo}{--}}
\newcommand{\hz}[1]{\textbf{#1}}
\resizebox{\textwidth}{!}{\begin{tabular}{@{}l l l c c cccc@{}}
\toprule
\textbf{Method} & \textbf{Decision model} & \textbf{Target grounding} &
\makecell{\faTachometer*\\\textbf{Control loop}} &
\makecell{\faBolt\\\textbf{Real-time}\\\textbf{control}} &
\makecell{\faDatabase\\\textbf{No robot}\\\textbf{action data}} &
\makecell{\faSnowflake\\\textbf{Frozen}\\\textbf{general VLM}} &
\makecell{\faEyeSlash\\\textbf{No extra}\\\textbf{perception}} &
\makecell{\faForward\\\textbf{Decoding-free}\\\textbf{grounding}} \\
\midrule
\rowcolor{rwGroup}
\multicolumn{9}{@{}l}{\hspace{3pt}\faRobot\ \textbf{Vision-language-action policies}} \\
OpenVLA-OFT~\citep{kim2025fine} & fine-tuned VLA & implicit in policy & action chunks & \no & \no & \no & \yes & \na \\
\rowcolor{rwStripe}
$\pi_{0.5}$~\citep{black2025pi05} & fine-tuned VLA & implicit in policy & 50\,Hz chunks & \no & \no & \no & \yes & \na \\
Real-time chunking~\citep{black2025rtc} & fine-tuned VLA & implicit in policy & 50\,Hz chunks & \yes & \no & \no & \yes & \na \\
\rowcolor{rwStripe}
Hi Robot~\citep{shi2025hirobot} & VLM + VLA & implicit in policy & 50\,Hz chunks & \yes & \no & \no & \yes & \na \\
DynamicVLA~\citep{xie2026dynamicvla} & compact VLA & implicit in policy & continuous inference & \yes & \no & \no & \yes & \na \\
\rowcolor{rwGroup}
\multicolumn{9}{@{}l}{\hspace{3pt}\faCode\ \textbf{Agentic systems with general models}} \\
Code as Policies~\citep{liang2023code} & frozen LLM & perception APIs & per program & \no & \yes & \yes & \no & \yes \\
\rowcolor{rwStripe}
OpenRUA~\citep{chu2026openrua} & frozen VLM agent & agent-written code, MoveIt & per command & \no & \yes & \yes & \no & \no \\
CaPtain~\citep{fan2026captain} & post-trained 4B & SAM~3, Molmo2 & per tool call & \no & \yes & \no & \no & \no \\
\rowcolor{rwStripe}
AgenticRoboRL~\citep{liu2026agenticroborl} & post-trained 9B & SAM~3, $\pi_{0.5}$ tool & per tool call & \no & \no & \no & \no & \yes \\
MotorMind~\citep{li2026motormind} & frozen VLM, five roles & VLM boxes, depth & per action sequence & \no & \yes & \yes & \yes & \no \\
\midrule
\rowcolor{rwOurs}
\textcolor{YaleBlue}{\faBolt\ \textbf{\MethodName{} (ours)}} & \textbf{frozen VLM} & \textbf{VLM attention, probe} & \textcolor{YaleBlue}{\textbf{20\,Hz servo, 5\,Hz VLM}} & \yes & \yes & \yes & \yes & \yes \\
\bottomrule
\end{tabular}}
\caption{\textbf{Comparison with related systems.} \emph{Control loop}: how often the robot receives a new command. For \MethodName{}, the controller runs at 20\,Hz and the VLM locates the target up to 5\,Hz. \emph{Real-time control}: the robot keeps acting while the model computes its next decision, so the world never waits for the model. \emph{No robot action data}: no policy is trained or called that learns actions from robot demonstrations. \emph{Frozen general VLM}: the decision model is an off-the-shelf model without robot-specific post-training. \emph{No extra perception}: no external detector, segmenter, pointing model, or motion planner. \emph{Decoding-free grounding}: the target is located without generating tokens.}
\label{tab:related_work_comparison}
\end{table*}

\subsection{Agentic Robotics with General-Purpose VLMs}
Another line of work uses general-purpose language and vision-language models as the decision maker. SayCan and Inner Monologue select and revise skills with language models~\citep{ahn2022saycan,huang2023inner}, Code as Policies writes robot programs~\citep{liang2023code}, and VoxPoser, ReKep, CoPa and MOKA turn model outputs into value maps, keypoint constraints or marked affordances for a motion planner~\citep{huang2023voxposer,huang2024rekep,huang2024copa,fang2024moka}. PIVOT selects actions by iterative visual prompting~\citep{nasiriany2024pivot}, and Gemini Robotics-ER adds embodied reasoning to a frontier VLM~\citep{geminirobotics2025}. Recent agentic harnesses such as CaP-X, ASPIRE, Harness VLA, ETA, Show-Harness, Guava, and MotorMind wrap a VLM with coding tools, skill libraries, frozen policies or structured action interfaces~\citep{fu2026capx,aspire2026,zhang2026harnessvla,chen2026etanewagenticparadigm,chen2026showharness,liu2026guava,li2026motormind}. These systems transfer to new tasks without policy training, but most follow a stop-and-think loop in which the robot waits for each model call, and many rely on external detectors and segmenters such as Grounding DINO and SAM~\citep{liu2023groundingdino,carion2025sam3segmentconcepts}. VoLo treats physical capabilities as interruptible tools and monitors execution while it runs~\citep{chen2026volo}. 

\subsection{Grounding from VLM Internals}
Most VLM-based robots obtain target locations from the model's text output or from a separate perception stack. Molmo and RoboPoint are trained to emit points as output tokens~\citep{deitke2024molmo,yuan2024robopoint}, and object-centric pipelines call open-vocabulary detectors and segmenters~\citep{liu2023groundingdino,carion2025sam3segmentconcepts}. Both add latency, either through autoregressive decoding or through extra models. Analysis work shows that the attention of multimodal models already concentrates on the regions relevant to a query, and that a few attention heads are sufficient for visual grounding~\citep{zhang2025mllmsknow,kang2025fewheads}. Inference speedups such as speculative decoding reduce generation cost~\citep{leviathan2023speculative}, but they do not remove the decoding step itself. \ParadigmName{} train probe on simulator-labelled reads, maps the attention of one prefill of the same frozen VLM to the target of the current motion block. Depth lifts the target pixel to 3-D four to five times per second, without decoding coordinates or calling an external detector.

\subsection{Manipulating Moving Objects}
Grasping moving objects has been studied with reachability-aware motion planning and tracking~\citep{akinola2021dynamicgrasping}. DynamicVLA argues that perception-to-execution latency makes standard VLAs act on stale observations when objects move, and it trains a compact model with continuous inference and the Dynamic Object Manipulation benchmark~\citep{xie2026dynamicvla}. Agentic VLM systems, in contrast, mostly assume a static world between model calls. \SystemName{} brings moving-object manipulation to a frozen VLM. Grounding reads the target back to back, and the 20\,Hz controller servoes toward the latest read before it runs the grasp and place blocks.

\section{\SystemName{}}
\label{sec:method}

\begin{figure*}[t]
    \centering
    \includegraphics[width=\linewidth]{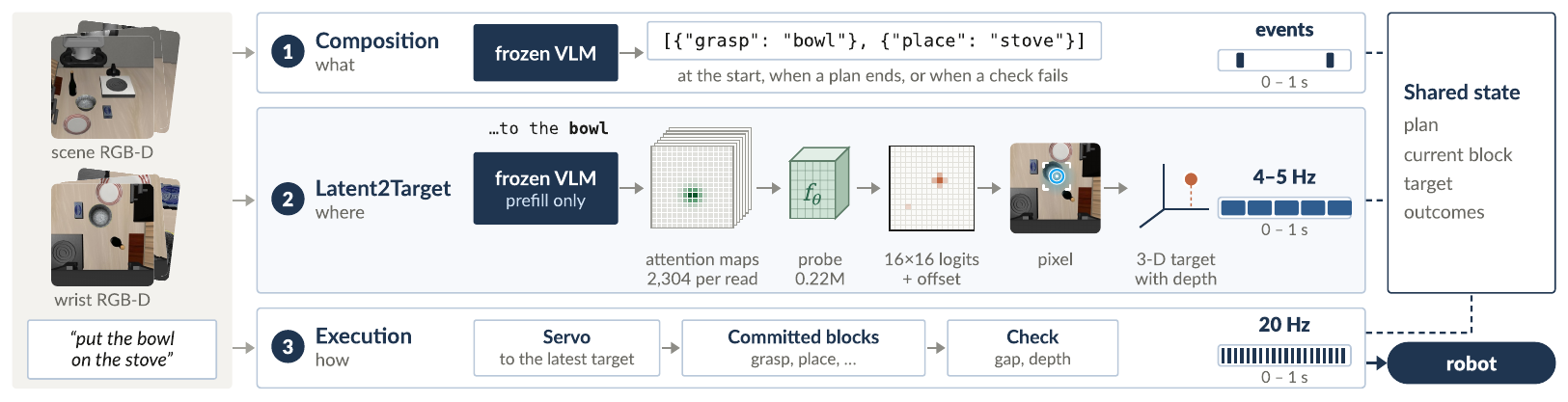}
    \vspace{-0.2in}
    \caption{\textbf{Overview of \SystemName{}.} \textbf{(1)}~At events, the frozen VLM composes a short plan of motion blocks. \textbf{(2)}~Four to five times per second, one prefill of the same VLM and a small probe on its attention ground the target of the current block, and depth lifts it to 3-D. \textbf{(3)}~At 20\,Hz, the controller servoes toward the latest target and runs committed blocks whose outcome it checks from the finger gap and depth.}
    \label{fig:method}
\end{figure*}

\begin{figure*}[t]
    \centering
    \includegraphics[width=\linewidth]{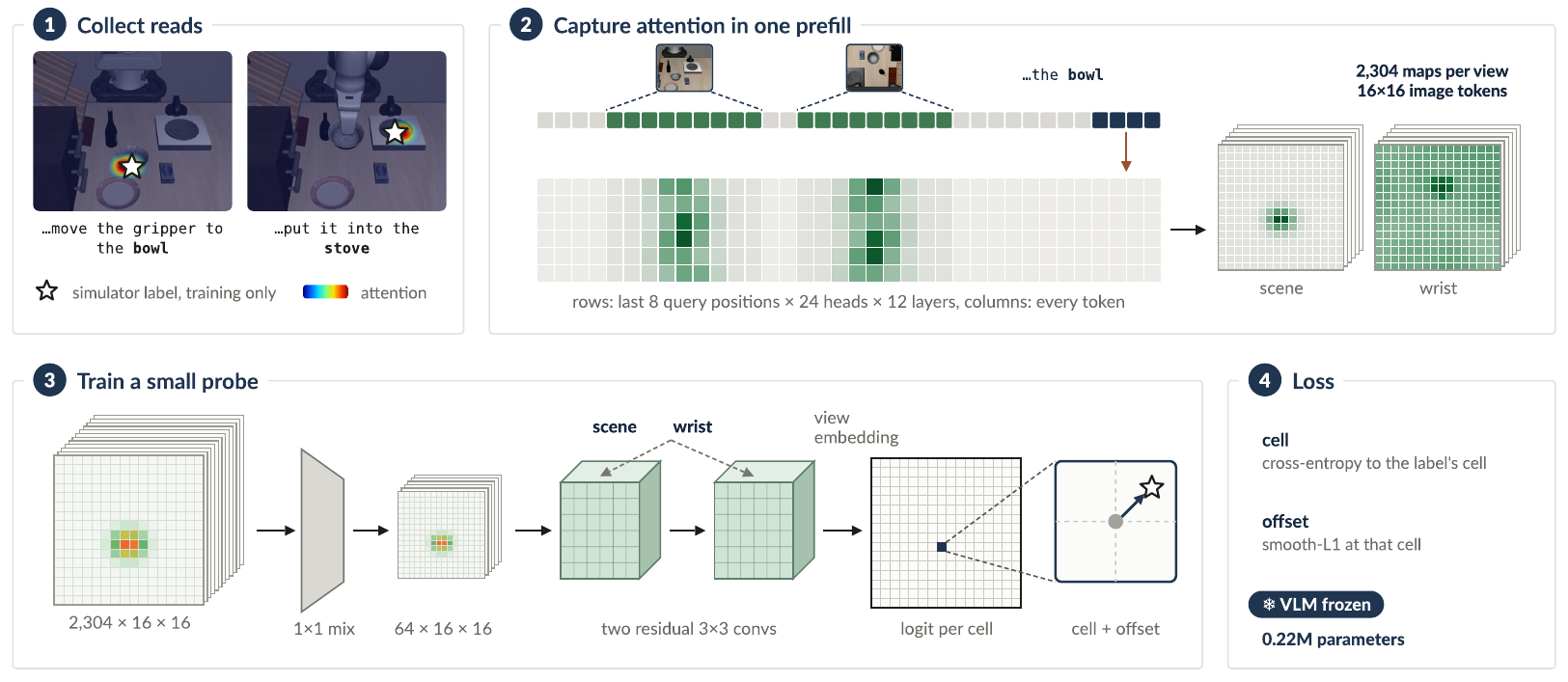}
    \caption{\textbf{Training the \ParadigmName{} probe.} \textbf{(1)}~Each training read pairs a query with the target pixel projected from the simulator's state, on reset seeds that evaluation never uses. \textbf{(2)}~One prefill of the frozen VLM returns, for the last 8 prompt positions, the attention of all 24 heads in its 12 full-attention layers over the image tokens, which gives 2,304 maps of 16$\times$16 cells per camera view. \textbf{(3)}~The probe mixes the maps into 64 channels with a 1$\times$1 convolution, refines them with a view embedding and two residual 3$\times$3 convolutions, and predicts a logit and an offset for each cell. \textbf{(4)}~Training uses cross-entropy on the label's cell and a smooth L1 loss on its offset.}
    \label{fig:probe}
\end{figure*}

Figure~\ref{fig:method} illustrates the overview of \SystemName{}. Composition and grounding query the same frozen VLM.

\subsection{Compositional Action Representation}
\label{sec:blocks}

Composition needs actions that the VLM can choose reliably and that the controller can execute. We design a set of essential motion blocks that can be assembled into many actions, including grasp, place, push, shut, turn, close.

During execution, the VLM is given view images, the instruction, the gripper state, and recent outcomes, and requested to reply with at most five blocks in one line of JSON, such as \texttt{[\{"grasp": "black bowl"\}, \{"place": "plate"\}]}. Constrained decoding keeps every reply executable, and a reply has at most 80 tokens. The VLM is asked again only when a plan runs out or a block fails its check, in which case a short note says what went wrong. When the last block is about to end, the next request is sent, so the next action can be ready in time.

\subsection{\ParadigmName{}: Continuous Latent Grounding}
\label{sec:grounding}

Given the observation $o$, the current block $a$, and its object $x$, \ParadigmName{} reads the target as $p = g_\theta(A(o, q(a, x)))$. Here $q$ is a query worded by the block, $A$ is the frozen VLM's attention after one prefill, and $g_\theta$ is a small probe. No tokens are decoded and no external model is called. Because $q$ depends on $a$, the read is an action target.

\noindent\textbf{Why a probe.}
Each block needs a target refreshed several times per second, for example, an object at 3\,cm/s drifts 3\,cm during a one-second query in dynamic tasks. Decoding coordinates as text costs a full decode per read, and external detectors add models that must be told which instance to find. The VLM's attention already concentrates on the queried object after one prefill~\citep{zhang2025mllmsknow,kang2025fewheads}, but over many heads and layers, so we train a small probe that turns it into a point.

\noindent\textbf{Reading the target.}
Each query is the two camera images followed by an action description that ends on the action target's name, such as ``Move the gripper to the black bowl''. The wording follows the block. Places read ``Put it into the plate'', and grasps with a reference read ``Next to the plate is a black bowl''. The server runs one prefill, generates no tokens, and returns the attention of the last 8 prompt positions over the image tokens, from every head in the 12 full-attention layers. The pixel comes from the wrist view when that view holds at least 35\% of the attention, which happens when the target is under the gripper, and from the scene view otherwise. Depth lifts it to a 3-D point. 

\noindent\textbf{Training the probe.}
The probe is a convolutional network with 0.22M parameters (Figure~\ref{fig:probe}). Its 1$\times$1 convolution mixes the 2,304 maps of one view into 64 channels, a learned embedding marks the view, and two residual 3$\times$3 convolutions give each cell of a 16$\times$16 grid a logit $\ell_c$ and an offset $\delta_c$ from the cell centre. Each training read pairs these maps with a target pixel $p^*$ projected from the simulator's state, at the object's centre for grasps, the handle bar for drawers, and the goal region, such as a basket's interior, for places. The pixel lies in cell $c^*$ at offset $\delta^*$, and the loss $\mathcal{L} = \mathrm{CE}(\ell, c^*) + \lambda\,\mathrm{SmoothL1}(\delta_{c^*}, \delta^*)$ is a cross-entropy over the 256 cells with label smoothing of 0.05, plus the offset error at the labelled cell, with $\lambda=2$. At run time, the target pixel is the centre of the highest-scoring cell plus its offset. We train on the reset seeds of 0 and 1 of LIBERO scenes, and evaluate on the unseen reset seeds and tasks suites. Training uses AdamW at a learning rate of $5\times10^{-4}$ on a one-cycle schedule, batches of 64, and 12 epochs, starting from a probe fitted on 13.8k of these reads.

\subsection{Multi-Rate Execution Harness}
\label{sec:harness}

Composition and grounding take tenths of a second to seconds, while the arm needs a command every 50\,ms. The harness therefore runs three loops over a shared state that holds the current block, the latest target, and recent outcomes. Composition runs at events, grounding runs back to back, and the controller runs at 20\,Hz. At every tick, the controller moves a reference point toward the latest target and servoes the tool to it, so each new read corrects the course while the arm moves. The VLM decides which blocks to run, on which object, in what order, and when the task is done, and it points at every target. The blocks are programmed controllers, and \SystemName{} composes them for new objects, wordings, layouts, and goals.

\section{Experiments}
\label{sec:experiments}

We evaluate \SystemName{} on simulated static benchmarks, dynamic moving-object tasks, grounding ablations, task perturbations, a new benchmark, and zero-shot real-robot deployment.

\subsection{Experimental Setup}
\label{sec:exp_setup}
We compare against four representative baselines: CaPtain~\citep{fan2026captain} and AgenticRoboRL~\citep{liu2026agenticroborl}, which post-train models for code generation or tool calling paired with SAM~3~\citep{carion2025sam3segmentconcepts} for perception, OpenRUA~\citep{chu2026openrua}, a coding agent, and MotorMind~\citep{li2026motormind}, which uses the same VLM as \SystemName{} but relies on text-decoded bounding boxes. Table~\ref{tab:main_results} summarizes the underlying models. To ensure a fair comparison, we apply 20\,Hz control pacing to every baseline. We define a control tick as \emph{idle} when the end-effector moves less than 1\,mm and the gripper command remains unchanged.

\begin{table*}[t]
\centering
\small
\setlength{\tabcolsep}{4.2pt}
\renewcommand{\arraystretch}{1.12}
\resizebox{\textwidth}{!}{\begin{tabular}{@{}l l l rrrrrrr rr@{}}
\toprule
& & & \multicolumn{7}{c}{\textbf{Success rate (\%) within budget}} & \multicolumn{2}{c}{\textbf{500\,s run}} \\
\cmidrule(lr){4-10}\cmidrule(l){11-12}
\textbf{Method} & \textbf{Models} & \textbf{Target from} & \textbf{10\,s} & \textbf{20\,s} & \textbf{50\,s} & \textbf{100\,s} & \textbf{200\,s} & \textbf{300\,s} & \textbf{500\,s} & \textbf{T$_\text{succ}$ (s)} & \textbf{Idle (s)} \\
\midrule
\multicolumn{12}{@{}l}{\emph{The VLM decodes the target as text}} \\
OpenRUA~\citep{chu2026openrua} & Qwen3.8-Flash-Next~\citep{qwen3.8flashnext} & agent-written code & 0.0 & 0.0 & 0.0 & 0.0 & 0.0 & 0.0 & 0.0 & -- & -- \\
OpenRUA~\citep{chu2026openrua} & Gemini 4 Hydrogen & agent-written code & 0.0 & 0.0 & 0.0 & 0.0 & 0.3 & 10.3 & 59.0 & 356.5 & 345.0 \\
MotorMind~\citep{li2026motormind} & Qwen3.8-Flash-Next & boxes, depth & 0.0 & 0.0 & 0.0 & 0.7 & 35.7 & 49.3 & 58.0 & 181.1 & 207.3 \\
\midrule
\multicolumn{12}{@{}l}{\emph{External perception models locate the target}} \\
AgenticRoboRL~\citep{liu2026agenticroborl} & 9B planner, $\pi_{0.5}$, SAM~3 & SAM~3, $\pi_{0.5}$ & 0.0 & 0.0 & 0.0 & 5.3 & 25.7 & 40.3 & 52.3 & 202.6 & 206.0 \\
CaPtain~\citep{fan2026captain} & 4B policy, SAM~3, Molmo2~\citep{clark2026molmo2} & Molmo2 points, SAM~3 & 0.0 & 0.0 & 0.0 & 46.3 & 75.7 & 76.0 & 78.0 & 68.7 & 47.3 \\
\midrule
\multicolumn{12}{@{}l}{\emph{\ParadigmName{}: the target is read from the VLM's attention}} \\
\textbf{\SystemName{}} & Qwen3.8-Flash-Next & attention, probe & \textbf{11.1} & \textbf{69.0} & \textbf{80.2} & \textbf{82.3} & \textbf{83.0} & \textbf{83.6} & \textbf{84.1} & \textbf{11.7} & \textbf{5.5} \\
\bottomrule
\end{tabular}}
\caption{\textbf{Methods, grouped by how each finds its target, and real-time results on LIBERO-PRO.} Success rate over 300 episodes of 15 suites, with the simulator running at 20\,Hz against the wall clock and never paused for the model. Success within a budget means the goal first holds before the budget ends. Each cell is the mean of three runs. T$_\text{succ}$ is the median time to success, and Idle the mean robot idle time per success.}
\label{tab:main_results}
\end{table*}

\begin{figure*}[t]
\centering
\includegraphics[width=\linewidth]{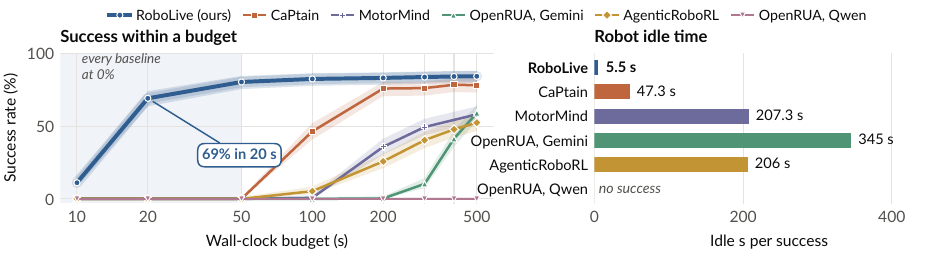}
\caption{\textbf{Success and idle time on 300 LIBERO-PRO episodes.} Left, success against the wall-clock budget, with 95\% Wilson intervals. Right, idle seconds per success.}
\label{fig:results}
\end{figure*}

\subsection{Experiment Results}
\label{sec:exp_libero} 
\begin{figure*}[t]
    \centering
    \includegraphics[width=\linewidth]{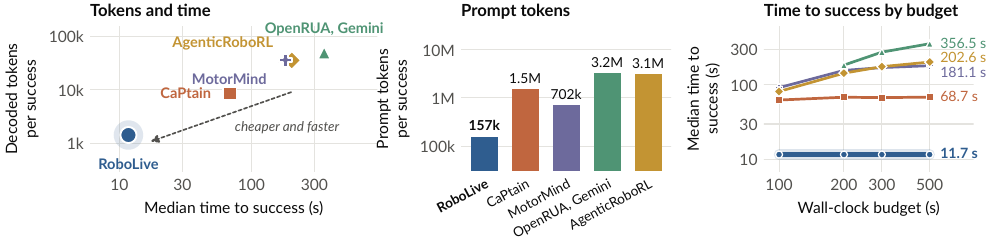}
    \caption{\textbf{Token efficiency and latency on LIBERO-PRO.} Left: decoded tokens per success versus median time to success. Middle: prompt tokens per success. Right: median time to success across time budgets from 100 to 500\,s.}
    \label{fig:token_clock}

\end{figure*}

We evaluate on the Spatial, Object, and Goal suites of LIBERO-PRO~\citep{zhou2026liberoprorobustfairevaluation}, testing each suite in its base form alongside four perturbation variants (modified language, objects, positions, and goals). Every evaluation uses reset seeds that the probe never saw in training.
\SystemName{} completes tasks in seconds where existing agentic baselines require minutes (Figure~\ref{fig:results}a). Within tight budgets of 20\,s and 50\,s, \SystemName{} solves 69.0\% and 80.2\% of episodes, respectively, whereas no baseline solves a single episode. Its median time to success is 11.7\,s, compared to 68.7 to 356.5\,s for the baselines. MotorMind, which uses the same frozen VLM to decode bounding boxes, requires a median of 181.1\,s, while OpenRUA with the same Qwen3.8-Flash-Next backbone fails to solve any episode. Even under a generous 500\,s budget, \SystemName{} achieves the highest overall success rate at 84.1\%, outperforming the strongest baseline CaPtain. Continuous closed-loop control is also more compute-efficient (Figure~\ref{fig:token_clock}), decoding roughly 1.4k tokens per success.

\begin{figure*}[t]
    \centering
    \includegraphics[width=\linewidth]{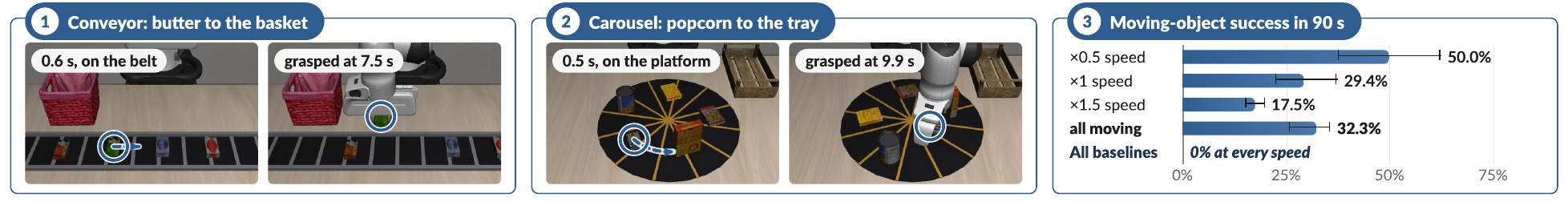}
    \caption{\textbf{Moving-object benchmark.} (1)~Grasping butter from a conveyor and (2)~popcorn from a carousel. The ring marks the target and the dashed line shows its trajectory over the next 6\,s. (3)~Success rate of \SystemName{} across 40 episodes per speed (mean and range over four runs).}
    \label{fig:dynamic}
\end{figure*}

\subsection{Dynamic Manipulation of Moving Objects}
\label{sec:exp_dynamic}

To test reactivity under non-stationary conditions, we evaluate on 20 moving-object tasks in which the target rides either a rotating carousel or a one-pass conveyor (Figure~\ref{fig:dynamic}). Targets move at $0.5\times$, $1\times$, and $1.5\times$ nominal speed (1.5 to 3.8\,cm/s at $1\times$) or remain stationary. \SystemName{} achieves an average success rate of 32.3\% on moving episodes. In contrast, while CaPtain solves 30.0\% of the stationary episodes, no agentic baseline solves a single moving episode. DynamicVLA~\citep{xie2026dynamicvla}, a VLA specifically designed for moving-object manipulation, also scores 0\% on this benchmark.

\begin{figure*}[t]
    \centering
    \includegraphics[width=\linewidth]{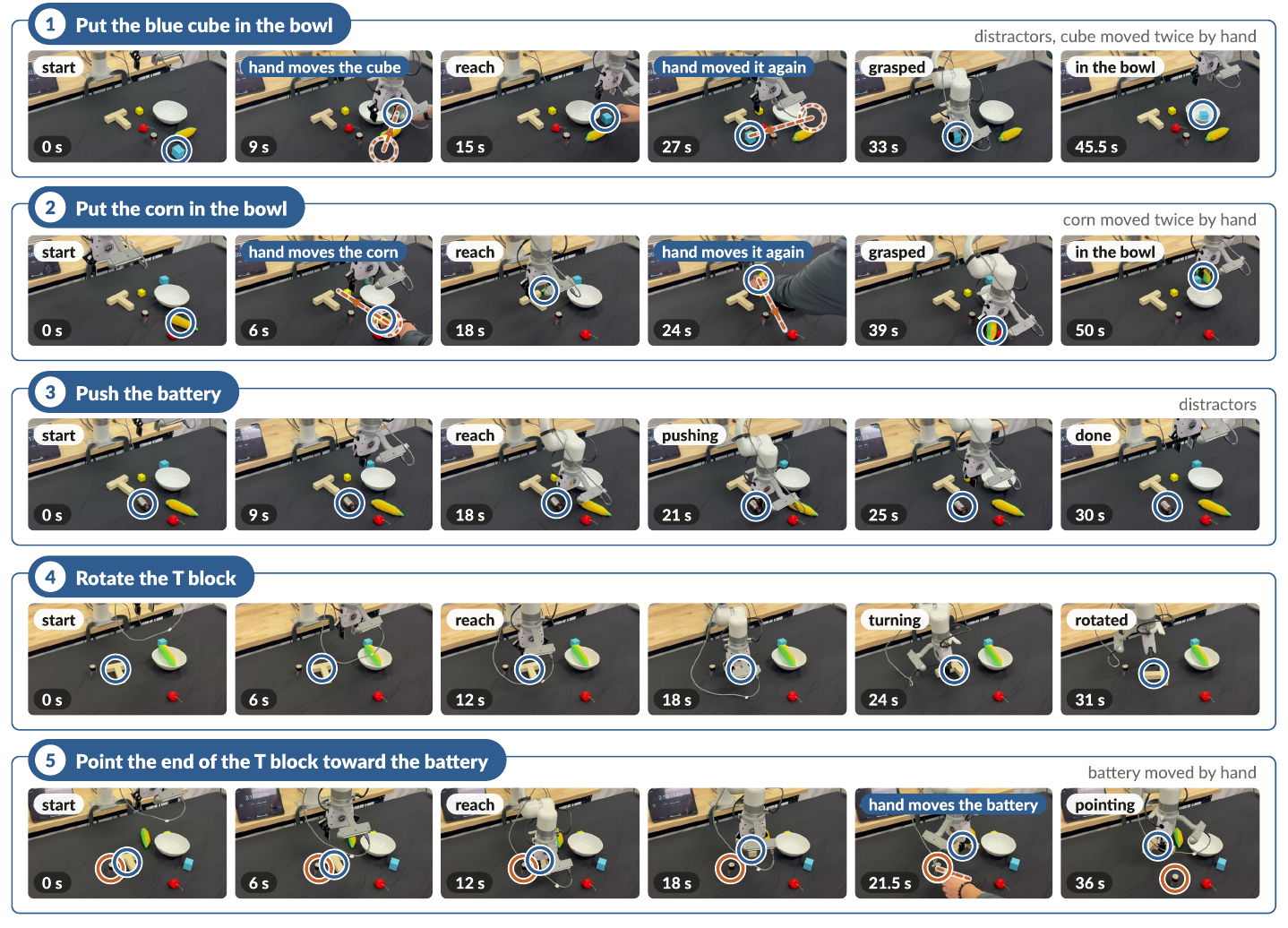}
    \caption{\textbf{Zero-shot real-robot runs on an xArm6.} Six frames from each run, with times in seconds from the start of the recording. Blue rings mark the target, orange rings the battery in (5), and dashed orange arrows show where a person moves an object. (1)~and (2)~Pick and place among distractors while a person moves the target. (3)~Pushing. (4)~Rotation. (5)~Pointing the end of the T block toward the battery while a person moves the battery.}
    \label{fig:real}
\end{figure*}

\begin{table}[tb]
\centering
\scriptsize
\setlength{\tabcolsep}{6pt}
\renewcommand{\arraystretch}{1.1}
\begin{tabular}{@{}l rrr rr rrrr@{}}
\toprule
& \multicolumn{3}{c}{\textbf{Suite family}} & \multicolumn{2}{c}{\textbf{Base vs.\ perturbed}} & \multicolumn{4}{c}{\textbf{Perturbation}} \\
\cmidrule(lr){2-4}\cmidrule(lr){5-6}\cmidrule(l){7-10}
\textbf{Method} & \textbf{Spatial} & \textbf{Object} & \textbf{Goal} & \textbf{Base} & \textbf{Pert.} & \textbf{Lan} & \textbf{Object} & \textbf{Swap} & \textbf{Task} \\
\midrule
OpenRUA (Qwen) & 0.0 & 0.0 & 0.0 & 0.0 & 0.0 & 0.0 & 0.0 & 0.0 & 0.0 \\
OpenRUA (Gemini) & 0.0 & 0.0 & 0.0 & 0.0 & 0.0 & 0.0 & 0.0 & 0.0 & 0.0 \\
AgenticRoboRL & 0.0 & 7.0 & 9.0 & 6.7 & 5.0 & 5.0 & 1.7 & 10.0 & 3.3 \\
CaPtain & 32.0 & 65.0 & 42.0 & 55.0 & 44.2 & 51.7 & 35.0 & 40.0 & 50.0 \\
\textbf{\SystemName{}} & \textbf{86.0} & \textbf{87.0} & \textbf{74.0} & \textbf{86.1} & \textbf{81.4} & \textbf{81.7} & \textbf{77.8} & \textbf{83.9} & \textbf{82.2} \\
\bottomrule
\end{tabular}
\caption{\textbf{Success rate (\%) at 100\,s by suite family and by LIBERO-PRO perturbation.} Each family has 100 episodes. Base has 60 episodes, the four perturbations 60 each, and Pert.\ pools the 240 perturbed episodes.}
\label{tab:perturbation}
\end{table}

\begin{figure*}[t]
\centering
\begin{minipage}[b]{0.5\textwidth}
\centering
\footnotesize
\setlength{\tabcolsep}{4pt}
\renewcommand{\arraystretch}{1.1}
\resizebox{\linewidth}{!}{\begin{tabular}{@{}l rrrr@{}}
\toprule
\textbf{Target from} & \textbf{Error} & \textbf{$<$4\,cm} & \textbf{Inst.} & \textbf{Time (s)} \\
\midrule
\textbf{\ParadigmName{} probe (ours)} & \textbf{21\,mm} & \textbf{90\%} & \textbf{90\%} & 0.19 \\
Attention, linear probe & 34\,mm & 62\% & 76\% & -- \\
Attention, learned map weights & 51\,mm & 38\% & 67\% & -- \\
Attention, heads picked with labels & 49\,mm & 40\% & 66\% & -- \\
Box decoded as text & 36\,mm & 61\% & 82\% & 3.3 \\
Point decoded as JSON & 40\,mm & 50\% & 87\% & 0.48 \\
Raw attention peak & 92\,mm & 15\% & 67\% & 0.17 \\
VLM-assisted SAM~3 & 37\,mm$^*$ & 19\% & 20\% & \textbf{0.06} \\
\bottomrule
\end{tabular}}
\captionof{table}{\textbf{Grounding on 300 held-out frames}, with one VLM and depth lift. Inst.\ is the right-instance rate on 200 look-alike reads. $^*$SAM~3 finds no mask on 198 reads. Median error is computed over valid predictions. }
\label{tab:grounding}
\end{minipage}\hfill
\begin{minipage}[b]{0.47\textwidth}
\centering
\footnotesize
\setlength{\tabcolsep}{3.5pt}
\renewcommand{\arraystretch}{1.1}
\resizebox{\linewidth}{!}{\begin{tabular}{@{}l rrr r@{}}
\toprule
\textbf{Arm} & \textbf{$\times$0.5} & \textbf{$\times$1} & \textbf{$\times$1.5} & \textbf{Total} \\
\midrule
\textbf{Full system} & \textbf{20.0/40} & \textbf{11.8/40} & \textbf{7.0/40} & \textbf{32.3\%} \\
Grounding capped at 1 read/s & 15.3/40 & 6.7/40 & 1.3/40 & 19.4\% \\
No tracker between reads & 12.7/40 & 3.3/40 & 2.3/40 & 15.3\% \\
VLM-assisted SAM~3 for \ParadigmName{} & 5.7/40 & 4.7/40 & 3.3/40 & 11.4\% \\
\bottomrule
\end{tabular}}
\captionof{table}{\textbf{Moving-object ablations} on 120 episodes of 90\,s, one change per row. Means of four full-system runs and three runs of each ablation.}
\label{tab:rate_ablation}
\end{minipage}
\end{figure*}

\subsection{Grounding Precision and Ablations}
\label{sec:exp_ablations}

High-frequency grounding is critical for dynamic tasks (Table~\ref{tab:rate_ablation}). We next isolate the accuracy and control-rate impact of the \ParadigmName{} probe (Tables~\ref{tab:grounding} and~\ref{tab:rate_ablation}). On held-out frames, the \ParadigmName{} probe is both the most accurate grounding method and 17$\times$ faster than decoding bounding boxes. VLM-assisted SAM~3 fails to produce a mask for most relational phrases, and prior attention readouts fall short. Heads selected with labels as in~\citep{kang2025fewheads} give 49\,mm error, and raw attention peaks~\citep{zhang2025mllmsknow} give 92\,mm. Learned map weights reach 51\,mm and a linear probe 34\,mm. Across all 2,880 held-out reads, the probe has a median error of 18.7\,mm, with 89.0\% of predictions within 4\,cm. Capping the grounding rate at 1\,Hz reduces moving-object success below that of any full-system run, removing the tracker lowers it to 15.3\%, and replacing the probe with VLM-assisted SAM~3 drops it to 11.4\%. On LIBERO-PRO, the same swap lowers success at 500\,s from 84.1\% to 19.3\% in a single run.

\subsection{Robustness to Perturbations}
\label{sec:exp_transfer}

LIBERO-PRO perturbs the language, the objects, their positions, and the goal of each base task. At a 100\,s budget, \SystemName{} solves 86.1\% of the 60 base episodes and 81.4\% of the 240 perturbed episodes, against 55.0\% and 44.2\% for CaPtain, the strongest baseline. Table~\ref{tab:perturbation} breaks these results down by suite family and perturbation. \SystemName{} leads on every suite family and every perturbation, with the largest gain on the Spatial suites, 86.0\% against 32.0\%.

\subsection{Transfer to New Tasks and Environments}
\label{sec:exp_robolab}

To evaluate the generalability of \SystemName{}, we test \SystemName{} zero-shot on eight conjunction tasks from RoboLab~\citep{yang2026robolab}, whose instructions combine objects with ``and'', ``or'', or ``then'', such as ``Put the cube then the banana in the bowl''. \SystemName{} uses the same planner, probe, and harness as on LIBERO-PRO, with no training on RoboLab or DROID data, and success is RoboLab's own success predicate, which our harness never reads. \SystemName{} succeeds on 6 of the 8 tasks (75.0\%), above $\pi_{0.5}$ (43.8\%), $\pi_0$-FAST (27.5\%), $\pi_0$ (12.5\%), GR00T N1.6 (10.0\%), and PaliGemma (3.8\%), all fine-tuned on DROID data and reported by RoboLab.

\begin{table}[tb]
\centering
\scriptsize
\setlength{\tabcolsep}{4pt}
\renewcommand{\arraystretch}{1.1}
\begin{tabular*}{\linewidth}{@{\extracolsep{\fill}}l ccc ccc ccc@{}}
\toprule
& \multicolumn{3}{c}{\textbf{MotorMind}~\citep{li2026motormind}} & \multicolumn{3}{c}{\textbf{ASPIRE}~\citep{aspire2026}} & \multicolumn{3}{c}{\textbf{\MethodName{}}} \\
\cmidrule(lr){2-4}\cmidrule(lr){5-7}\cmidrule(l){8-10}
\textbf{Task} & \textbf{Succ.} & \textbf{Exec.\ (s)} & \textbf{Wall (s)} & \textbf{Succ.} & \textbf{Exec.\ (s)} & \textbf{Wall (s)} & \textbf{Succ.} & \textbf{Exec.\ (s)} & \textbf{Wall (s)} \\
\midrule
Cube to bowl         & 5/5 & 231.2 & 337.3 & 4/5 & 36.3 & 101.4 & 5/5 & 28.1 & 37.3 \\
Battery into box     & 5/5 & 267.1 & 298.4 & 4/5 & 46.9 & 115.4 & 4/5 & 34.1 & 38.2 \\
Pushing              & 5/5 & 67.4  & 101.0 & 0/5 & --   & --    & 5/5 & 12.3 & 15.2 \\
Stacking             & 5/5 & 159.0 & 348.0 & 4/5 & 60.4 & 165.6 & 5/5 & 26.7 & 28.3 \\
Rotation 180$^\circ$ & 5/5 & 100.7 & 177.6 & 1/5 & 42.8 & 106.6 & 5/5 & 11.2 & 13.4 \\
\bottomrule
\end{tabular*}
\caption{\textbf{Real-robot comparison on the xArm6.} Succ.\ counts successful trials. Exec.\ is the time the robot spends executing arm and gripper commands, and Wall the full wall-clock time of the mission, both averaged over the successful trials. Five trials per task. CaP-X~\citep{fu2026capx} did not succeed on any task within 1300\,s and is not listed.}
\label{tab:real_compare}
\end{table}

\subsection{Zero-Shot Real-Robot Evaluation}
\label{sec:exp_real}

Finally, we deploy the simulation-trained probe zero-shot on a physical xArm6 robot without any real-robot fine-tuning. We evaluate five tasks (five trials each, 25 trials in total) against three stop-and-think agents: MotorMind, ASPIRE~\citep{aspire2026}, and CaP-X~\citep{fu2026capx} (Table~\ref{tab:real_compare}, Figure~\ref{fig:real}). To test online reactivity, the cube-to-bowl task includes a human disturbance in which the cube is relocated mid-trial, forcing the robot to re-localize it. Figure~\ref{fig:real} shows further runs with more distractors, a person moving the target, pushing, rotation, and a real-time pointing task.

\SystemName{} succeeds in 24 of 25 trials and completes each task in 13.4 to 38.2\,s, 2.7$\times$ to 8.0$\times$ faster than the fastest baseline. MotorMind succeeds in all 25 trials but requires 101.0 to 348.0\,s per task. ASPIRE succeeds in 13 of 25 trials, failing every pushing trial, and CaP-X fails to complete any task within 1300\,s.



\section{Conclusion}
\label{sec:conclusion}
In this work, we investigate whether the internal representations of frozen, general-purpose VLMs can directly support real-time, closed-loop robotic manipulation. Existing systems typically construct explicit spatial representations or learn action representations, whereas \SystemName{} continuously extracts control-relevant spatial information already present in a frozen VLM. Through \ParadigmName{}, a compositional action representation, and a multi-rate execution harness, \SystemName{} achieves substantially faster manipulation than existing agentic approaches, enables reactive manipulation of moving objects, and transfers zero-shot to a real robot without real-robot training data. These results show that latent grounding is an effective alternative to explicit spatial decoding and learned action policies for robotic control.

\clearpage

\bibliography{main}

\end{document}